\pdfoutput=1
\documentclass[11pt]{article}
\usepackage[a4paper,margin=2.4cm]{geometry}
\usepackage[T1]{fontenc}
\usepackage[utf8]{inputenc}
\usepackage{lmodern}
\usepackage{amsmath,amssymb,amsthm}
\usepackage{booktabs,multirow,array}
\usepackage{graphicx}
\usepackage{xcolor}
\usepackage[numbers,sort&compress]{natbib}
\usepackage[colorlinks=true,linkcolor=blue!50!black,citecolor=blue!50!black,urlcolor=blue!50!black]{hyperref}
\usepackage{caption}
\hypersetup{pdftitle={How much EEG is in an EEG foundation model? A first-principles measure of what pretraining learns},pdfauthor={Jeet Bandhu Lahiri and Siddharth Panwar}}
\newtheorem{proposition}{Proposition}
\newtheorem{lemma}{Lemma}
\theoremstyle{remark}
\newtheorem{remark}{Remark}
\newcommand{\abx}{\operatorname{ABX}}
\newcommand{\E}{\mathbb{E}}

\title{How much EEG is in an EEG foundation model?\\[6pt]
\Large A first-principles measure of what pretraining learns}

\author{Jeet Bandhu Lahiri$^{1}$\qquad Siddharth Panwar$^{1,2}$\\[8pt]
\small $^1$School of Computing and Electrical Engineering, Indian Institute of Technology Mandi, India\\
\small $^2$Mannas\\[6pt]
\small Corresponding author: Jeet Bandhu Lahiri (\href{mailto:d23146@students.iitmandi.ac.in}{d23146@students.iitmandi.ac.in})}
\date{}

\begin{document}
\maketitle

\begin{abstract}
\noindent\textbf{Objective.}
Pretraining is what makes an EEG foundation model, yet nothing measures what it learns. Pretext losses say how well a model fills in masked signal. Benchmarks score the encoder together with fine-tuning, heads and datasets, and disagree. We ask whether pretraining organises an EEG representation by what the EEG means.
\textbf{Approach.}
We define $\eta$, an ABX discriminability index computed on the frozen pretrained encoder with real EEG. Two independent windows of one patient in one state are compared with a third in which one clinical meaning is changed by a controlled amount in natural units: the background state, an interictal epileptiform discharge (IED) at its natural signal-to-noise ratio, or the discharge's location. We prove that $\eta$ is zero for maps blind to the change, unbiased, invariant to similarity transforms and driven to zero by noise. A random-initialisation twin of each model isolates what pretraining added. Under a frozen specification we scored 15 open foundation models and tested pre-registered predictions in held-out patients and three external datasets.
\textbf{Main results.}
$\eta$ was reliable across disjoint patients ($\rho=0.95$) and predicted how each embedding organises unmanipulated EEG in held-out patients, across models and within architecture (six of six tests). Six of eight external predictions held after Holm correction, including eyes-open/closed geometry at a new centre (202 subjects, $\rho=0.84$), the effect of pretraining there ($\rho=0.90$), and seizure geometry in 48 patients from a third centre ($\rho=0.72$). Cross-subject nearest-neighbour accuracy was not predicted. Pretraining raised $\eta$ in 11 of 14 working models, almost entirely through background state. No model organised discharges beyond band-power level, and every standard embedding was blind to discharge location, mostly because it averages over channels.
\textbf{Significance.}
$\eta$ measures what pretraining has put into an EEG representation, without labels and in physiological units, and gives future models a target to check on every checkpoint.
\end{abstract}


\section{Introduction}

EEG foundation models are pretrained on thousands of hours of unlabelled scalp EEG: contrastively \citep{kostas2021bendr,yang2023biot}, by masked reconstruction or token prediction \citep{jiang2024labram,wang2025cbramod,ma2026codebrain,xiao2025brainomni,barmpas2025neurorvq,elouahidi2025reve,doner2025luna,kulkarni2026manas2,jain2026axon}, by joint-embedding prediction \citep{guetschel2024sjepa} or by self-distillation \citep{wang2025eegdino}. The premise is that pretraining teaches a model what EEG is, so that later tasks need few labels. That premise has not been tested where it lives, in the pretrained representation.

Two kinds of evidence are used instead, and neither answers the question. The pretext loss says how well a model reconstructs masked samples or matches augmented views. It does not say whether an eyes-closed window and a sleep window end up in different places. Downstream benchmarks \citep{xiong2026eegfmbench,liu2026compass,chen2026arena,yang2026worth} score the encoder together with the adaptation protocol, the task head and the datasets, which are hard to separate, and they disagree. A comparison of 20,000 evaluations finds that foundation models win most tasks \citep{chen2026arena}. Controlled audits find that band power, compact supervised networks or a randomly initialised copy often match them \citep{yang2026worth,jeon2026controlled,wang2026audit,mayelasserre2026perils}. Two published benchmarks rank the models they share almost in reverse (Section~\ref{sec:m5}). Probing studies come closer by asking what a frozen embedding contains \citep{tang2026capture,wang2026audit,sirca2026beyond}, but a trained probe measures what can be decoded, not how the representation is organised \citep{alain2016probes,hewitt2019control}.

So the question that defines the field, what pretraining learned, has no direct measurement. Such a measurement should work on the frozen pretrained encoder exactly as released. It should need no training and no labels at test time, have an exact chance level, respect the invariances of an embedding, and give its answer in units a neurophysiologist can read.

Two older fields supply the parts. In speech, minimal-pair ABX discriminability measures whether a representation is phonetic \citep{schatz2013abx,versteegh2015zerospeech}: A and B differ in one phoneme, X is another token of A, and the representation is phonetic to the degree that X lies nearer to A than to B. Psychophysics measures discrimination as a function of the size of a change and reports a threshold \citep{green1966sdt,wichmann2001psychometric}.

We bring both to EEG. The meaning of an EEG window is what a clinical report records \citep{kane2017glossary,beniczky2017score}: the background state, transient findings such as interictal epileptiform discharges (IEDs), and where those findings are. We build minimal pairs of real EEG that differ in one of these by a controlled amount in natural units, and count how often a model's geometry places an independent window of the same meaning nearer than the changed one. The result, $\eta$, is the area under the chance-corrected psychometric function. Each model is compared with a random-initialisation twin of the same architecture, so the difference $\Delta\eta$ is what pretraining added.

Our contributions are:
\begin{enumerate}\setlength\itemsep{1pt}
\item a definition of $\eta$ from first principles, with a control-variate estimator and four proved properties: exact zero for blind maps, unbiasedness with a variance bound, invariance, and a large-noise limit with an explicit dependence on embedding dimension (Section~\ref{sec:method});
\item a pre-registered study of 15 open EEG foundation models, their twins and 8 reference feature sets: instrument checks, a held-out test that $\eta$ predicts how embeddings organise real EEG, and an account of what pretraining did and did not learn (Sections~\ref{sec:study1} and~\ref{sec:results});
\item a pre-registered external validation at a new centre, in new subjects and in clinical seizure recordings from a third centre (Section~\ref{sec:study2});
\item concrete targets for future pretraining, each of which $\eta$ can check (Section~\ref{sec:discussion}).
\end{enumerate}
The code is public (Section~\ref{sec:availability}).

\section{Related work}

\paragraph{Evaluating EEG foundation models.}
EEG-FM-Bench \citep{xiong2026eegfmbench}, EEG-FM-Compass \citep{liu2026compass} and a 20,000-evaluation study \citep{chen2026arena} compare models across downstream datasets and adaptation protocols. Controlled studies isolate the value of pretraining against random initialisation, band power and tuned supervised baselines \citep{yang2026worth,jeon2026controlled,wang2026audit,mayelasserre2026perils}, or isolate one design choice such as the temporal feature extractor \citep{yuce2026temporal}. Montage robustness has been measured representationally and functionally \citep{steglich2026montage}, and a vision foundation model applied to EEG images turns out to be competitive \citep{wang2026vision}. All of these measure performance after some training. $\eta$ measures the pretrained geometry and involves none.

\paragraph{What embeddings contain.}
Linear and ridge probes recover hand-crafted EEG features from embeddings, and erasure tests ask which of them a task relies on \citep{tang2026capture,wang2026audit,sirca2026beyond}. Similarity indices such as CKA \citep{kornblith2019cka} and cross-model convergence analyses \citep{huh2024platonic,waehner2026platonic} compare representations with each other rather than with a physiological reference. Rank-based measures such as RankMe \citep{garrido2023rankme} need no labels but are blind to meaning.

\paragraph{Minimal pairs.}
ABX discriminability is the standard intrinsic test of speech representations \citep{schatz2013abx,versteegh2015zerospeech}, and model metamers ask which input changes a network ignores \citep{feather2023metamers}. $\eta$ carries the ABX logic over to EEG and adds three things: graded changes in natural units, which turn the result into a psychometric function with a threshold; a control variate that makes the estimate exact at chance; and validation against how embeddings organise real, unmanipulated EEG in patients the index never saw.

\section{The index}\label{sec:method}

\subsection{Principles}
We start from five commitments.
\begin{enumerate}\setlength\itemsep{1pt}
\item \textbf{A window is one realisation.} A 10-s scalp EEG window is one realisation of a process. Its meaning is the state of that process as a clinical neurophysiologist would report it \citep{kane2017glossary,beniczky2017score}: the background state (rhythms and their spectral organisation, such as wake versus sleep or eyes open versus closed), transient findings superimposed on it (here IEDs), and where those findings are. The sample path itself means nothing. Two windows of one patient in one state mean the same thing.
\item \textbf{EEG-ness is geometry.} A representation $f$ has EEG-ness to the degree that its geometry separates windows by meaning across independent realisations.
\item \textbf{Invariance.} Rotating, translating or uniformly rescaling an embedding gives an equivalent representation, so the measure must ignore these operations. We use Euclidean distance in the model's own space.
\item \textbf{Lost information cannot help.} A map that ignores a change in meaning must score exactly chance, and added noise must push the score toward chance. So $X$, $A$ and $B$ are three independent realisations, and the change is made to $B$ itself. Had $X$ and $A$ shared a sample path (two crops of one recording, say) while $B$ did not, a map that encodes only the sample path would place $X$ nearer to $A$ and beat chance without registering any meaning.
\item \textbf{Natural units.} Each change is measured in its own natural unit, a subject's own state change or a real IED at its own amplitude, so that thresholds can be read physiologically.
\end{enumerate}

\subsection{Definition}
\begin{figure}[t]\centering
\includegraphics[width=\textwidth]{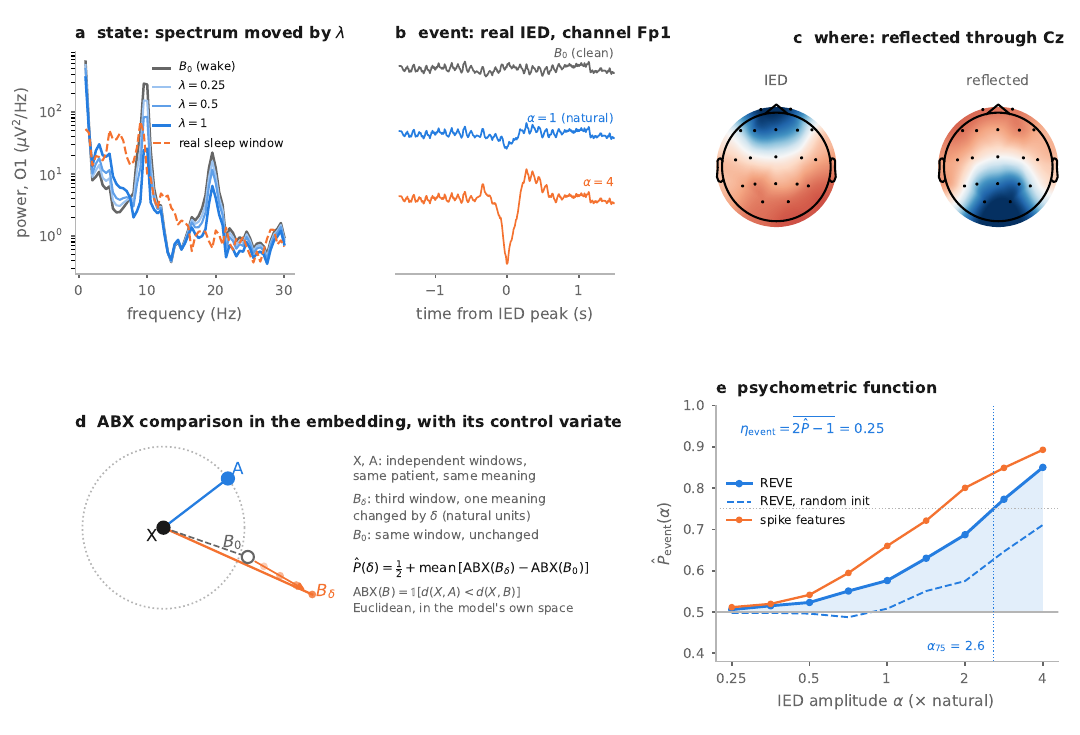}
\caption{\textbf{The index, on real EEG.}
\textbf{a}~State family: the spectrum of one wake window (O1) moved a fraction $\lambda$ toward the same patient's sleep state, with a real sleep window of that patient for comparison.
\textbf{b}~Event family: another patient's averaged real IED inserted at its natural signal-to-noise ratio ($\alpha=1$) and at $4\times$.
\textbf{c}~Where family: the inserted IED's topography at its peak, and its reflection through the vertex (same waveform and energy).
\textbf{d}~The ABX comparison. $X$ and $A$ are independent realisations of one meaning; $B_\delta$ is a third window with one meaning changed by $\delta$, and $B_0$ is the same window unchanged, whose comparison has expectation exactly $\tfrac12$ over the random choice of roles.
\textbf{e}~A psychometric function (REVE, event family). The family score is the mean of $2\hat P-1$ over the ladder (shaded), and $\alpha_{75}$ is the amplitude detected three times in four. Dashed: REVE's random-initialisation twin. Spike features are shown for reference.}\label{fig:method}
\end{figure}

Each comparison uses three real windows from one patient in one state, with onsets at least 30~s apart (10~s, so that windows do not overlap, in the one-minute EEGMMIDB runs). One of the three, drawn at random, plays $B$: $B_\delta$ is that window with a single meaning $k$ changed by $\delta$ natural units, and $B_0$ is the same window unchanged. The other two play $X$ and $A$, in both orders. The outcome for encoder $f$ is
\begin{equation}
\abx(X,A,B) = \mathbb{1}\big[d(f(X),f(A)) < d(f(X),f(B))\big] + \tfrac12\,\mathbb{1}\big[d(f(X),f(A)) = d(f(X),f(B))\big],
\end{equation}
where $d$ is the Euclidean distance between embeddings. In floating point, distance differences within $\tau=10^{-5}$ of the bank's median $X$--$A$ distance count as ties. The psychometric function is $P_k(\delta) = \E[\abx(X,A,B_\delta)]$, the expectation running over patients, windows and role assignments. Over $n$ anchors we estimate it with $B_0$ as a control variate:
\begin{equation}\label{eq:cv}
\hat P_k(\delta) = \tfrac12 + \frac1n\sum_{i=1}^n\Big[\abx(X_i,A_i,B_{i,\delta}) - \abx(X_i,A_i,B_{i,0})\Big].
\end{equation}
where each anchor's two terms are averaged over its role orders (and, for events, over both directions; Section~\ref{sec:families}). The family score is the chance-corrected area over a fixed, log-spaced ladder $\delta_1<\dots<\delta_L$, and $\eta$ averages the three families:
\begin{equation}
\eta_k = \frac1L\sum_{j=1}^L \big(2\hat P_k(\delta_j)-1\big), \qquad \eta = \tfrac13\big(\eta_{\text{state}}+\eta_{\text{event}}+\eta_{\text{where}}\big).
\end{equation}
$\eta_k$ is 0 at chance and 1 when the change is always detected (Figure~\ref{fig:method}). For reading, but not as part of $\eta$, we also report $\delta_{75}$, the level at which an isotonic fit \citep{robertson1988order} of $\hat P_k$ reaches $3/4$, the usual two-alternative threshold \citep{green1966sdt}.

\subsection{Formal properties}\label{sec:props}
Fix a family $k$, a level $\delta$ and an encoder $f$, and write $z_W=f(W)$ for the embedding of window $W$. For anchor $i$, let $S_i(\delta)$ be the ABX outcome with $B_{i,\delta}$, averaged over the anchor's role orders, and $N_i=S_i(0)$ the outcome with $B_{i,0}$, so that (\ref{eq:cv}) reads $\hat P_k(\delta)=\tfrac12+\tfrac1n\sum_i[S_i(\delta)-N_i]$. The window that plays $B$ is drawn uniformly from the three, independently of everything else. Nothing below depends on how the change is made: in the second direction of the event family, for instance, the three windows carry the discharge and the change removes it from $B$. The tie band $\tau\ge0$ is taken not to depend on the role draw (Appendix~\ref{app:proofs} discusses the implementation). Proofs are in Appendix~\ref{app:proofs}.

\begin{proposition}[Blindness scores exactly zero]\label{prop:zero}
\leavevmode
\begin{enumerate}\setlength\itemsep{0pt}
\item If $z_{B_{i,\delta}}=z_{B_{i,0}}$ for every anchor and level, then $\hat P_k(\delta)=\tfrac12$ and $\hat\eta_k=0$ in every sample, whatever the windows.
\item If the change leaves the joint law of each anchor's embeddings unchanged, then $P_k(\delta)=\tfrac12$ at every level and $\E\hat\eta_k=0$.
\end{enumerate}
A constant encoder satisfies (i) for every family. An encoder that ignores its input, such as features drawn afresh for each window, satisfies (ii).
\end{proposition}

Part (i) makes Principle~4 exact. $B_\delta$ keeps $B_0$'s sample path, so a map that registers the sample path but not the meaning returns the same embedding for both and scores zero in every sample, not only on average. Invariance to reflecting the whole scalp does not satisfy (i) for the where family, because $B_\delta$ reflects the discharge and not the background. For channel-pooled power features, the reflection leaves the discharge's own contribution unchanged and acts only through background--discharge cross terms of zero mean (Lemma~\ref{lem:pool}). This is why V5 predicts $\eta_{\text{where}}\approx0$ for channel-averaged band power, rather than exactly 0.

\begin{proposition}[Unbiasedness and variance]\label{prop:unbiased}
\leavevmode
\begin{enumerate}\setlength\itemsep{0pt}
\item For any encoder and any windows, $\E[N_i\mid\text{windows}]=\tfrac12$ exactly, the expectation running over the role draw. Hence $\hat P_k(\delta)$ has the same conditional mean as the plain estimator $\tfrac1n\sum_iS_i(\delta)$, and $\E\hat P_k(\delta)=P_k(\delta)$.
\item Let $\varepsilon_i=\|z_{B_{i,\delta}}-z_{B_{i,0}}\|$ be the displacement the change causes in the embedding, and $m_i$ the smallest null margin $|d(z_X,z_{B_{i,0}})-d(z_X,z_A)|$ over the anchor's role orders. Then $S_i(\delta)\ne N_i$ only if $m_i\le\varepsilon_i+\tau$, and
\begin{equation}\label{eq:varbound}
\operatorname{Var}\hat P_k(\delta)\;\le\;\frac1n\sum_{i=1}^n\Pr(m_i\le\varepsilon_i+\tau),
\end{equation}
with a further factor $1/n$ if the anchors are independent. If $f$ is continuous and $B_{i,\delta}\to B_{i,0}$ as $\delta\to0$, the bound falls to at most the probability of a tie, whereas the plain estimator keeps the variance of the chance-level outcomes $N_i$.
\end{enumerate}
\end{proposition}

The control variate is therefore exact at chance and most useful where the plain estimator is noisiest, at small changes. At the top of a ladder, where $S_i$ saturates while $N_i$ keeps its variance, it can cost a little precision. Section~\ref{sec:validity} measures both effects.

\begin{proposition}[Invariance]\label{prop:inv}
\leavevmode
\begin{enumerate}\setlength\itemsep{0pt}
\item Let $g(z)=cQz+t$, with $c>0$, $t$ a vector and $Q$ a matrix with orthonormal columns (a rotation or reflection, possibly into a higher dimension). Because $\tau$ is set relative to the median $X$--$A$ distance, every ABX outcome of $g\circ f$ equals that of $f$, ties included, and so do $\hat P_k$, $\eta_k$, $\eta$, $\delta_{75}$ and the bootstrap intervals.
\item In general, $\eta$ depends on $f$ only through the comparisons of $d(z_X,z_B)$ with $d(z_X,z_A)\pm\tau$ over the bank's triplets, so any re-embedding that preserves them leaves it unchanged.
\end{enumerate}
$\eta$ is not invariant to rescaling individual coordinates, so we report standardised Euclidean and cosine distances as robustness checks.
\end{proposition}

\begin{proposition}[Embedding noise]\label{prop:noise}
Fix one triplet with embeddings $x,a,b\in\mathbb{R}^D$, and write $\alpha=x-a$, $\beta=x-b$ and $\Delta=\|\beta\|^2-\|\alpha\|^2$. Add independent noise $\mathcal{N}(0,\sigma^2I_D)$ to every embedding, and let $T=\tilde d^{\,2}(X,A)-\tilde d^{\,2}(X,B)$ for the noisy distances $\tilde d$, so that the ABX outcome is correct when $T<0$. Then
\begin{equation}\label{eq:noise}
\E[T] = -\Delta, \qquad \operatorname{Var}[T] = 8\sigma^2\big(\|\alpha\|^2+\|\beta\|^2-\alpha\!\cdot\!\beta\big) + 12D\sigma^4 .
\end{equation}
Consequently:
\begin{enumerate}\setlength\itemsep{0pt}
\item as $\sigma\to\infty$, $\Pr(T<0)\to\tfrac12$ for every triplet, so $P_k(\delta)\to\tfrac12$ and $\E\hat\eta_k\to0$;
\item if the noise is scaled to the embedding's RMS spread $s$, as $\sigma = \mathrm{sd}\cdot s/\sqrt{D}$, then
\[
\frac{\operatorname{SD}[T]}{|\E T|}=\frac{\mathrm{sd}\sqrt{8c+12\,\mathrm{sd}^2}}{\kappa\sqrt D},\qquad c=\frac{\|\alpha\|^2+\|\beta\|^2-\alpha\cdot\beta}{s^2},\quad\kappa=\frac{|\Delta|}{s^2}.
\]
Under the normal approximation to $T$, accurate for large $D$, a triplet with $\Delta>0$ is scored correctly with probability about $\Phi\big(\kappa\sqrt D/(\mathrm{sd}\sqrt{8c+12\,\mathrm{sd}^2})\big)$. At a fixed relative noise level, higher-dimensional embeddings therefore keep more of their discriminability, and erasing a fixed fraction of it needs $\mathrm{sd}$ to grow as $D^{1/4}$ once the quadratic term dominates.
\end{enumerate}
\end{proposition}

\begin{remark}[Range and small noise]
The population $P_k(\delta)$ lies in $[0,1]$, but the unbiased estimator (\ref{eq:cv}) lies in $[-\tfrac12,\tfrac32]$, so a sample $\eta_k$ can fall slightly outside $[-1,1]$; it never did here. Proposition~\ref{prop:noise} does \emph{not} make $\eta$ monotone in $\sigma$ for small $\sigma$, and no such guarantee holds triplet by triplet. Small noise moves $\hat\eta$ by amounts comparable to its sampling error (Section~\ref{sec:validity}).
\end{remark}

\subsection{The three families}\label{sec:families}
All three families use real EEG: 19 channels of the 10--20 system, common average reference, $\mu$V, 200~Hz, 10-s windows.

\paragraph{State.}
$B_\delta$ is $B_0$ with its spectrum moved a fraction $\lambda$ toward the same subject's other state. We estimate the subject's per-channel log power ratio $R(f)$ (state B over state A) from Welch spectra of its other windows: every window of the anchor's state except $B$'s own, and every window of the other state except the endpoint window described below. $X$ and $A$ therefore contribute to the estimate; Section~\ref{sec:validity} shows that this matters little. $R$ is smoothed over 1.5~Hz, clipped to power ratios between 1/20 and 20, and applied between 0.5 and 40~Hz, tapering to zero below 0.25~Hz and above 45~Hz. The window's amplitude spectrum is multiplied by $\exp(\lambda R/2)$ with its phases kept, on a 20-s context from which the central 10~s are cropped and re-referenced. $\lambda=1$ is the subject's own state change, and the ladder runs from $\lambda=0.125$ to 1 in half-octave steps (7 levels). There are two contrasts: vigilance (wake versus sleep, clinical EEG) and reactivity (eyes open versus closed, the Berger effect \citep{berger1929}). $\eta_{\text{state}}$ is their mean. A real window of the other state is kept as an endpoint check (V8).

\paragraph{Event.}
Each patient with at least 8 consistent expert-marked IEDs contributes an averaged IED, the `averaged spike' of clinical source imaging. Marks are aligned to the peak of the 1--30~Hz global field power within $\pm250$~ms. IEDs whose peak topography correlates at least 0.6 with the dominant one are averaged from $-0.5$ to $+0.7$~s under a Tukey(0.4) taper, and the template is rescaled to the patient's median single-IED peak. On insertion it is multiplied by the ratio of the target window's background RMS to the source patient's, so that $\alpha=1$ keeps that IED's natural signal-to-noise ratio. A template from one patient goes into IED-free windows of 7 other patients, at an independent random time in each (peak uniform between 2 and 8~s). We use both directions: $X$ and $A$ clean with $B$ gaining the IED, and $X$ and $A$ carrying it with $B$ clean. The ladder is $\alpha=0.25$--4 in 3-dB steps (9 levels), which spans the 7--27~dB range (1st--99th percentile) of single-IED SNRs.

\paragraph{Where.}
$X$, $A$ and $B_0$ carry the IED. $B_\delta$ carries it reflected through the vertex, left--right and front--back, the two exact symmetries of the 10--20 layout. Waveform, energy and timing are unchanged; only the location moves. The reflected topography differs from the original in every template ($1-r$ between 0.85 and 1.95). The ladder is $\alpha$, as for events.

\paragraph{The raw signal.}
Every change is visible in the raw waveform, but raw geometry is set by the sample path, and $\eta$ should say so. With independent, zero-mean backgrounds, a change moves the mean squared distance from $X$ to $B$ only through the energy it adds to $B$ or removes from it, apart from small overlap terms between independently timed discharges (Appendix~\ref{app:proofs}). The design balances these terms. The morph runs in both directions between a subject's two states. The discharge is added to $B$ in one direction of the event family and removed from it in the other. The reflection leaves energy unchanged. To first order the terms cancel, which is why the raw waveform scores near zero (V2).

\subsection{Uncertainty}
95\% intervals come from 2,000 two-way cluster bootstrap replicates \citep{field2007bootstrap}. Each replicate makes one multinomial draw over all patients and subjects. A state anchor is weighted by its subject, and an event or where anchor by the product of its source-template patient and its target patient. All encoders share the draws, so differences between encoders are paired.

\section{Study 1: design}\label{sec:study1}

\subsection{Data}
Clinical EEG with IEDs came from vepiset \citep{lin2025vepiset}: 84 patients (CC BY) with expert IED marks, five expert region labels and wake/sleep marks. We split the patients into halves A (43) and B (41), stratified by whether they had an IED template and both states, ordered by the SHA-256 of the patient identifier and assigned alternately. This gave 31 IED templates (16 in A, 15 in B), whose median residual background lies 31~dB below the template peak.

Eyes-open and eyes-closed EEG came from the PhysioNet EEGMMIDB baseline runs R01 and R02 \citep{schalk2004bci2000,goldberger2000physionet}, subjects 1--20 split 10/10, with a 0.5~Hz high-pass, a 60~Hz notch, resampling from 160 to 200~Hz and an average reference.

The banks hold 80 vigilance anchors in half A (12 patients) and 100 in half B (15 patients); 112 event and where anchors in A (16 sources, 41 targets) and 105 in B (15 sources, 38 targets); and 120 reactivity anchors (20 subjects). Each anchor carries its whole ladder: 11,963 windows in all, with another 2,436 unmanipulated vepiset windows for the natural-window criteria below.

\subsection{Encoders}\label{sec:encoders}
The roster is 15 open EEG foundation models with public checkpoints that accept a 10-s, 19-channel input, chosen without regard to whether any benchmark reports them (Table~\ref{tab:roster}). Each model is scored as released: the pretrained checkpoint, loaded through braindecode \citep{schirrmeister2017deep}, frozen and never fine-tuned. Channels are mapped natively or by spherical-spline interpolation \citep{perrin1989splines}, each model gets its own input scaling and sampling rate, and the embedding is the mean over the model's output tokens.

To separate what pretraining learned from what the architecture gives for free, every model has a random-initialisation twin: the same architecture with seed-0 weights. Eight reference feature sets anchor the scale: a constant (collapse); the raw waveform (input space); per-channel log band power; channel-averaged band power (no spatial information); spike features, the per-channel maximum Teager energy \citep{kaiser1990teager} and line length \citep{esteller2001linelength}; an `expert' concatenation of band power and spike features; covariance tangent space (CSD) \citep{barachant2012riemann}; and a random convolutional network.

An encoder counts as functional if a subject-grouped linear probe decodes state with AUROC $\ge0.70$. Non-functional encoders are reported but never ranked or correlated.

\begin{table}[t]\centering\small
\caption{\textbf{The 15 open EEG foundation models}, each scored from its public pretrained checkpoint. $D$: dimension of the mean-pooled embedding. Params: encoder parameters as loaded.}\label{tab:roster}
\resizebox{\textwidth}{!}{\begin{tabular}{@{}llrrl@{}}\toprule
Model & Pretraining objective & $D$ & Params (M) & Reference\\\midrule
BENDR & contrastive & 2048 & 157.1 & \citep{kostas2021bendr}\\
BIOT & contrastive + supervised & 256 & 3.2 & \citep{yang2023biot}\\
LaBraM & masked VQ-token prediction & 200 & 5.8 & \citep{jiang2024labram}\\
EEGPT & latent alignment + masked reconstruction & 2048 & 25.3 & \citep{wang2024eegpt}\\
S-JEPA & joint-embedding prediction & 64 & 3.5 & \citep{guetschel2024sjepa}\\
CBraMod & masked reconstruction & 200 & 4.9 & \citep{wang2025cbramod}\\
CodeBrain & tokeniser + masked code prediction & 200 & 106.5 & \citep{ma2026codebrain}\\
REVE & masked autoencoding, 4D positions & 512 & 69.2 & \citep{elouahidi2025reve}\\
LUNA & masked reconstruction, topology-agnostic & 256 & 6.6 & \citep{doner2025luna}\\
BrainOmni & tokeniser + masked (EEG+MEG) & 4096 & 14.0 & \citep{xiao2025brainomni}\\
EEG-DINO & hierarchical self-distillation & 200 & 4.5 & \citep{wang2025eegdino}\\
ST-EEGFormer & masked autoencoding & 512 & 25.3 & \citep{yang2026worth}\\
NeuroRVQ & residual-VQ tokens + masked & 200 & 6.5 & \citep{barmpas2025neurorvq}\\
PRATIBHA-2 (MANAS-2) & masked modelling, constrained reconstruction & 512 & 92.9 & \citep{kulkarni2026manas2}\\
AXON & masked autoencoding, axis-factorised & 512 & 118.6 & \citep{jain2026axon}\\\bottomrule
\end{tabular}}
\end{table}

\subsection{Pre-registration}\label{sec:prereg}
The specification, the scoring code and the unit tests were frozen and hashed before any foundation model was scored with them. Deviations are logged with dates (Appendix~\ref{app:deviations}). The reference feature sets were scored before the freeze, to check the instrument.

\paragraph{Instrument checks.}
\begin{description}\setlength\itemsep{0pt}
\item[V1] A collapsed encoder scores 0.
\item[V2] The input space has no meaning discriminability.
\item[V3] Some reference reaches the top of every ladder.
\item[V4] Embedding noise never raises $\eta$ by more than 0.03, and at sd~1 it lowers $\eta$ for every encoder with $\eta>0.05$.
\item[V5] Specificity: spatially blind band power has $\eta_{\text{where}}\approx0$; spike features score $\eta_{\text{event}}>\eta_{\text{state}}$; channel-averaged band power scores $\eta_{\text{state}}>\eta_{\text{where}}$.
\item[V6] $\eta$ is invariant to similarity transforms.
\item[V7] Model rankings agree across disjoint halves ($\rho\ge0.80$).
\item[V8] The morph behaves like a real state change ($\rho\ge0.60$ between $P_{\text{state}}(\lambda{=}1)$ and $P$ for the real other-state window).
\end{description}

\paragraph{Natural-window criteria.}
These ask how a frozen embedding organises real, unmanipulated windows by the same meanings, in the half on which $\eta$ was not computed. Each criterion is the probability that a same-meaning window is nearer than a different-meaning one, averaged over anchors within a patient and then over patients, with the distance used for $\eta$. $R_{\text{state}}$ averages two within-subject retrievals, wake/sleep (IED-free clinical windows) and eyes open/closed. $R_{\text{IED}}$ compares, within patient and state, the patient's other IED windows with its IED-free windows. $R_{\text{region}}$ compares other patients' IED windows that share the expert region label with those that do not.

\paragraph{Hypotheses.}
\begin{description}\setlength\itemsep{1pt}
\item[M1] \emph{Pretraining raises $\eta$}: $\Delta\eta=\eta(\text{pretrained})-\eta(\text{twin})>0$ in a majority of functional models (one-sided sign test).
\item[M2] \emph{$\eta$ predicts natural geometry} (primary): for each family, $\eta_k$ predicts its criterion on held-out patients. The statistic is the cross-fitted Spearman $\rho_{cf}=\tfrac12[\rho(\eta_A,R_B)+\rho(\eta_B,R_A)]$, computed across models and within architecture ($\Delta$ pretrained $-$ twin), with a one-sided permutation $p$ ($10^5$ permutations of model labels, applied jointly to both halves) and Holm correction \citep{holm1979} over the 6 tests.
\item[M3] \emph{Specificity}: in the $3\times3$ matrix of $\rho_{cf}$, each family's own criterion dominates.
\item[M4] \emph{Intervention}: a linear head trained on $\eta$'s triplets from one half raises the other half's $R_{\text{state}}$ and $R_{\text{IED}}$ above the frozen embedding.
\item[M5] \emph{Published benchmarks}: descriptive only.
\end{description}

\section{Study 2: external validation (design)}\label{sec:study2}
Study~2 was pre-registered and frozen before any new window was embedded (Appendix~\ref{app:deviations}). Its predictors are the Study~1 scores, read from a file whose hash is in the freeze record, and the instrument is unchanged.

\paragraph{Data.}
LEMON \citep{babayan2019lemon} is resting EEG from the MPI Leipzig Mind--Brain--Body study, recorded on a different system at a different centre: 16 alternating one-minute eyes-closed and eyes-open blocks per subject, used as preprocessed by the provider. Of 203 subjects, 202 met the inclusion rules (one lacked more than three of the 19 channels), giving 808 state anchors and 3,174 natural windows in halves of 101 subjects. Missing channels, usually T7, were spline-interpolated, and every window lies inside one block.

EEGMMIDB-new is the 89 EEGMMIDB subjects not used in Study~1, processed exactly as before (none excluded; 534 state anchors, 890 natural windows).

TUSZ, added in Addendum~A and frozen before any TUH signal was read \citep{obeid2016tuh}, is clinical EEG with expert seizure annotations from Temple University Hospital. We used only its dev and eval splits, whose patients are disjoint from the split some models were fine-tuned on, and only patients with at least two seizures of at least 20~s. Ictal windows start 5~s after onset, at most 4 per seizure and 16 per patient. Interictal windows come from the same recordings, at least 120~s from any annotated seizure, 16 per patient, evenly spaced. Processing matches Study~1's EEGMMIDB pipeline. Windows were cut on the server that holds the corpus, with a dependency-free EDF reader that agreed with MNE to $6\times10^{-13}$~$\mu$V.

\paragraph{Measures.}
All use frozen embeddings and Euclidean distance. $\eta_{\text{rea}}^{\text{ext}}$ is the reactivity contrast of the state family, recomputed on the new data. $R_{\text{rea}}^{\text{ext}}$ is natural within-subject eyes-open/closed retrieval. kNN$^{\text{ext}}$ is a training-free downstream measure: each natural window is labelled eyes open or closed by majority vote of its $k=10$ nearest windows from \emph{other} subjects, and the score is balanced accuracy per subject, averaged over subjects.

\paragraph{Hypotheses.}
All are one-sided, on the 14 functional pretrained models, with Holm correction.
\begin{description}\setlength\itemsep{0pt}
\item[E1] Study~1 $\eta_{\text{state}}$ predicts $R_{\text{rea}}^{\text{LEMON}}$.
\item[E2] LEMON $\eta_{\text{rea}}$ predicts LEMON $R_{\text{rea}}$ across subject halves (cross-fitted).
\item[E3] Study~1 $\eta_{\text{state}}$ predicts kNN$^{\text{LEMON}}$.
\item[E4] Within architecture, the change in Study~1 $\eta_{\text{state}}$ due to pretraining predicts the change in $R_{\text{rea}}^{\text{LEMON}}$.
\item[E5] Study~1 $\eta_{\text{state}}$ predicts $R_{\text{rea}}$ in the new EEGMMIDB subjects.
\end{description}
Addendum~A adds three hypotheses on TUSZ, with Holm correction run jointly over E1--E8. A seizure changes both rhythm and transients, so the single predictor is the overall Study~1 $\eta$.
\begin{description}\setlength\itemsep{0pt}
\item[E6] Study~1 $\eta$ predicts $R_{\text{seiz}}$: within patient, the probability that an ictal window from \emph{another} seizure is nearer to an ictal window than an interictal window is. Drawing positives from other seizures removes any advantage of temporal proximity.
\item[E7] Study~1 $\eta$ predicts kNN$_{\text{seiz}}$, the cross-patient kNN balanced accuracy for ictal versus interictal ($k=10$).
\item[E8] Within architecture, $\Delta\eta$ predicts $\Delta R_{\text{seiz}}$.
\end{description}

\paragraph{Instrument check.} Study~1 $\eta_{\text{rea}}$ is compared with LEMON $\eta_{\text{rea}}$ over all functional encoders; $\rho\ge0.70$ counts as reproduced.

\section{Results}\label{sec:results}

\subsection{The instrument behaves as designed}\label{sec:validity}
V1--V3 and V5--V8 passed. The constant encoder scored exactly 0 (V1). The raw waveform scored $-0.014$ [$-0.048$, 0.017], with every family interval including 0 (V2). At the top of each ladder, references reached $P=0.93$ (state), 0.89 (event) and 0.86 (where) (V3). All three specificity contrasts went the predicted way, and spatially blind band power scored $\eta_{\text{where}}=-0.005$ [$-0.033$, 0.022] (V5). Similarity transforms changed $\eta$ by nothing beyond machine precision (V6). The ranking of the 33 functional encoders reproduced across disjoint halves of patients, templates and subjects: $\rho=0.95$ overall, and 0.92, 0.89 and 0.70 for state, event and where (V7). The morph's top level tracked the real other-state window, $\rho=0.97$ (V8).

V4 failed in one model. Noise never raised $\eta$ by more than 0.013 (limit 0.03), but BrainOmni, the only 4096-dimensional embedding, went from 0.094 to 0.097 at sd~1. Proposition~\ref{prop:noise} explains why: at a fixed relative noise level, the noise in an ABX comparison shrinks as $1/\sqrt{D}$. An exploratory sweep from sd~0.25 to 32 bore this out (Figure~\ref{fig:noise}). Every encoder's $\eta$ fell below 0.03 by sd~16. The fraction kept at sd~1 rose with $D$ ($\rho=0.59$, $p=0.0008$, $n=29$), and rescaling sd by $(D/256)^{1/4}$ removed most of that dependence ($\rho=0.23$ at sd~1, $-0.34$ at sd~2). Small noise moved $\eta$ either way, by at most 0.022 over the whole sweep, about the size of its sampling error, as the Remark anticipates.

The choice of distance barely matters. Over the 14 pretrained models, $\eta$ with standardised Euclidean distance had a rank correlation of 0.93 with the primary $\eta$ (largest change 0.05), and with cosine distance 0.95 (largest change 0.04).

The estimator behaved as Proposition~\ref{prop:unbiased} says. Over the 14 working models, at the lowest rung of each ladder, the control variate cut the variance of the per-anchor outcome by a median factor of 4 (state), 51 (event) and 16 (where). Over the whole ladder, where it can also add variance at the saturated top, the family scores' variance fell by median factors of 1.5, 6.6 and 11.9; in one case (a state score) it rose by 3\%. The tie band decided at most 9 of 31,836 comparisons for any non-constant encoder.

The morph's spectral ratio includes $X$ and $A$ among the windows it is estimated from (Section~\ref{sec:families}), so $B_\delta$ depends weakly on them. An exploratory re-estimate without them changed the foundation models' $\eta_{\text{state}}$ by $-0.015$ to $+0.006$ and kept their order ($\rho=0.98$). At a matched number of estimation windows, leaving out $X$ and $A$ rather than two other windows lowered $\eta_{\text{state}}$ by a median of 0.012 (at most 0.028). CSD and expert features rose under both re-estimates (CSD from 0.50 to 0.68), so their rise reflects a noisier ratio from fewer windows, not $X$ and $A$. With the frozen estimate, the morph at $\lambda=1$ was detected about as often as the real other-state window (median difference $-0.01$ for the foundation models), in line with V8.

\subsection{\texorpdfstring{$\eta$}{eta} predicts how embeddings organise real EEG in held-out patients}\label{sec:m2}
All six pre-registered M2 tests were supported after Holm correction, and the two halves agreed in sign in every test (Table~\ref{tab:m2}; Figure~\ref{fig:main}F--H). Across models, $\eta_{\text{state}}$ predicted $R_{\text{state}}$ with $\rho_{cf}=0.86$, $\eta_{\text{event}}$ predicted $R_{\text{IED}}$ with 0.64, and $\eta_{\text{where}}$ predicted $R_{\text{region}}$ with 0.48. Within architecture, where only pretraining differs, the same tests gave 0.84, 0.60 and 0.41.

\begin{table}[t]\centering\small
\caption{\textbf{M2 (pre-registered): $\eta$ on one patient half predicts the natural criterion on the other.} Cross-fitted Spearman $\rho_{cf}$; one-sided permutation $p$ ($10^5$); Holm correction over the 6 tests. $n=14$ functional pretrained models.}\label{tab:m2}
\resizebox{\textwidth}{!}{\begin{tabular}{@{}llcccccc@{}}\toprule
Family $\to$ criterion & Level & $\rho_{cf}$ & $\rho(\eta_A,R_B)$ & $\rho(\eta_B,R_A)$ & $p$ & $p_{\text{Holm}}$ & \\\midrule
state $\to R_{\text{state}}$ & across models & +0.86 & +0.86 & +0.85 & $3\times10^{-5}$ & $<0.001$ & supported\\
 & within architecture & +0.84 & +0.91 & +0.78 & $5\times10^{-5}$ & $<0.001$ & supported\\
event $\to R_{\text{IED}}$ & across models & +0.64 & +0.72 & +0.55 & 0.004 & 0.017 & supported\\
 & within architecture & +0.60 & +0.63 & +0.58 & 0.007 & 0.022 & supported\\
where $\to R_{\text{region}}$ & across models & +0.48 & +0.47 & +0.49 & 0.010 & 0.022 & supported\\
 & within architecture & +0.41 & +0.54 & +0.27 & 0.024 & 0.024 & supported\\\bottomrule
\end{tabular}}
\end{table}

Each family predicted its own criterion best (M3): state 0.86 against 0.73 and 0.16; event 0.64 against 0.36 and 0.35; where 0.48 against 0.17 and 0.16. Partialling out the other two families left 0.83, 0.58 and 0.53 ($p<10^{-4}$, 0.014 and 0.006; exploratory).

Three secondary analyses (uncorrected) point the same way. Pooling all 33 functional encoders, twins and references included, gave $\rho=0.93$ (state), 0.72 (event) and 0.43 (where). $\eta$ on wake/sleep predicted eyes-open/closed retrieval ($\rho=0.79$), and the reverse also held (0.73). Against linear-probe criteria, which measure decodable information rather than geometry, the correlations were weaker for state (0.33) and where (0.29) and similar for events (0.67). $\eta$ tracks how the representation is organised, not just what it contains.

Two more random-initialisation seeds per architecture (robustness analysis R1, specified in the Study~2 registration) sharpened the within-architecture result. With the mean of three twins as the baseline, $\rho_{cf}$ rose to 0.91 (state), 0.74 (event) and 0.53 (where), all $p_{\text{Holm}}<0.006$. Part of the noise in the seed-0 analysis was the twin.

\subsection{External validation (Study~2 and Addendum~A)}\label{sec:s2results}
Six of eight pre-registered predictions held after Holm correction over E1--E8 (Table~\ref{tab:s2}). Every prediction about within-subject geometry held: at a new centre, in new subjects and in clinical seizure recordings from a third centre. Both predictions about cross-subject classification failed.

\begin{table}[t]\centering\small
\caption{\textbf{Study~2 and Addendum~A: pre-registered predictions from the frozen Study~1 scores.} 14 functional pretrained models; Spearman $\rho$; one-sided permutation $p$ ($10^5$); Holm over E1--E8. E2 is a cross-fitted $\rho_{cf}$ computed on the new data alone.}\label{tab:s2}
\begin{tabular}{@{}llrrrc@{}}
\toprule
& Prediction & $\rho$ & $p$ & $p_{\text{Holm}}$ & Supported\\
\midrule
E1 & Study~1 $\eta_{\text{state}}$ $\to$ LEMON $R_{\text{rea}}$ & 0.84 & 0.0002 & 0.001 & yes\\
E2 & LEMON $\eta_{\text{rea}}$ $\to$ LEMON $R_{\text{rea}}$ (cross-fitted) & 0.76 & 0.0007 & 0.003 & yes\\
E3 & Study~1 $\eta_{\text{state}}$ $\to$ LEMON kNN & 0.35 & 0.11 & 0.13 & no\\
E4 & $\Delta\eta_{\text{state}}$ $\to$ $\Delta R_{\text{rea}}$, LEMON (within architecture) & 0.90 & $<10^{-5}$ & $<10^{-4}$ & yes\\
E5 & Study~1 $\eta_{\text{state}}$ $\to$ EEGMMIDB-new $R_{\text{rea}}$ & 0.92 & $<10^{-5}$ & $<10^{-4}$ & yes\\
E6 & Study~1 $\eta$ $\to$ TUSZ $R_{\text{seiz}}$ & 0.72 & 0.002 & 0.009 & yes\\
E7 & Study~1 $\eta$ $\to$ TUSZ kNN & 0.42 & 0.066 & 0.13 & no\\
E8 & $\Delta\eta$ $\to$ $\Delta R_{\text{seiz}}$, TUSZ (within architecture) & 0.67 & 0.005 & 0.016 & yes\\
\bottomrule
\end{tabular}
\end{table}

The instrument reproduced first. Recomputed on LEMON, $\eta_{\text{rea}}$ ranked the 33 functional encoders as Study~1 had ($\rho=0.91$; criterion 0.70). Its values were lower (PRATIBHA-2 0.28 against 0.61), as expected for a different population, amplifier and preprocessing, but the order held.

Study~1's $\eta_{\text{state}}$, computed on other people recorded with other amplifiers, predicted how each embedding separates eyes open from eyes closed in 202 LEMON subjects ($\rho=0.84$, E1). The effect of pretraining carried over as well: the models whose $\eta_{\text{state}}$ pretraining raised most in Study~1 gained the most real geometry at LEMON ($\rho=0.90$, E4). On LEMON alone, $\eta$ predicted the natural criterion across disjoint halves of subjects ($\rho_{cf}=0.76$, E2). In the 89 EEGMMIDB subjects that Study~1 never used, $\rho=0.92$ (E5). Simple features still won at LEMON. CSD ($R_{\text{rea}}=0.99$) and band power (0.90) beat every foundation model, the best being REVE (0.89), PRATIBHA-2 (0.88) and AXON (0.87).

On TUSZ, Study~1's $\eta$ predicted how strongly each embedding separates seizure from interictal EEG within a patient, across 48 patients ($\rho=0.72$, E6). Positives come only from other seizures, so this is not recognition of the same event. Within architecture, pretraining gains in $\eta$ predicted gains in seizure geometry ($\rho=0.67$, E8). Here the best models matched the references: $R_{\text{seiz}}$ was 0.84 for EEGPT and 0.81 for PRATIBHA-2 and AXON, against 0.82 for band power and expert features and 0.80 for CSD. In a secondary analysis, $\eta_{\text{state}}$ alone predicted $R_{\text{seiz}}$ more strongly ($\rho=0.88$) than $\eta_{\text{event}}$ (0.41) or $\eta_{\text{where}}$ (0.48). In these recordings, seizure geometry follows a model's sensitivity to background state.

$\eta$ did not significantly predict training-free kNN accuracy among the 14 pretrained models, at LEMON ($\rho=0.35$, E3) or on TUSZ (0.42, E7). Apart from S-JEPA, these models' kNN scores sat in a narrow band (LEMON 0.66--0.75, TUSZ 0.66--0.78), which makes their ranking fragile, and secondary analyses were more favourable: $k=5$ gave $\rho=0.52$ ($p=0.03$) at LEMON, and over all 33 functional encoders $\rho$ was 0.76 at LEMON and 0.48 on TUSZ ($p<0.003$). The likelier reason is design. $\eta$ is within-subject: $X$, $A$ and $B$ always come from one person. Cross-subject neighbours also depend on how far apart different people's EEG lie, which $\eta$ deliberately leaves out.

\subsection{What pretraining learned}\label{sec:learned}
\begin{figure}[p]\centering
\includegraphics[width=\textwidth]{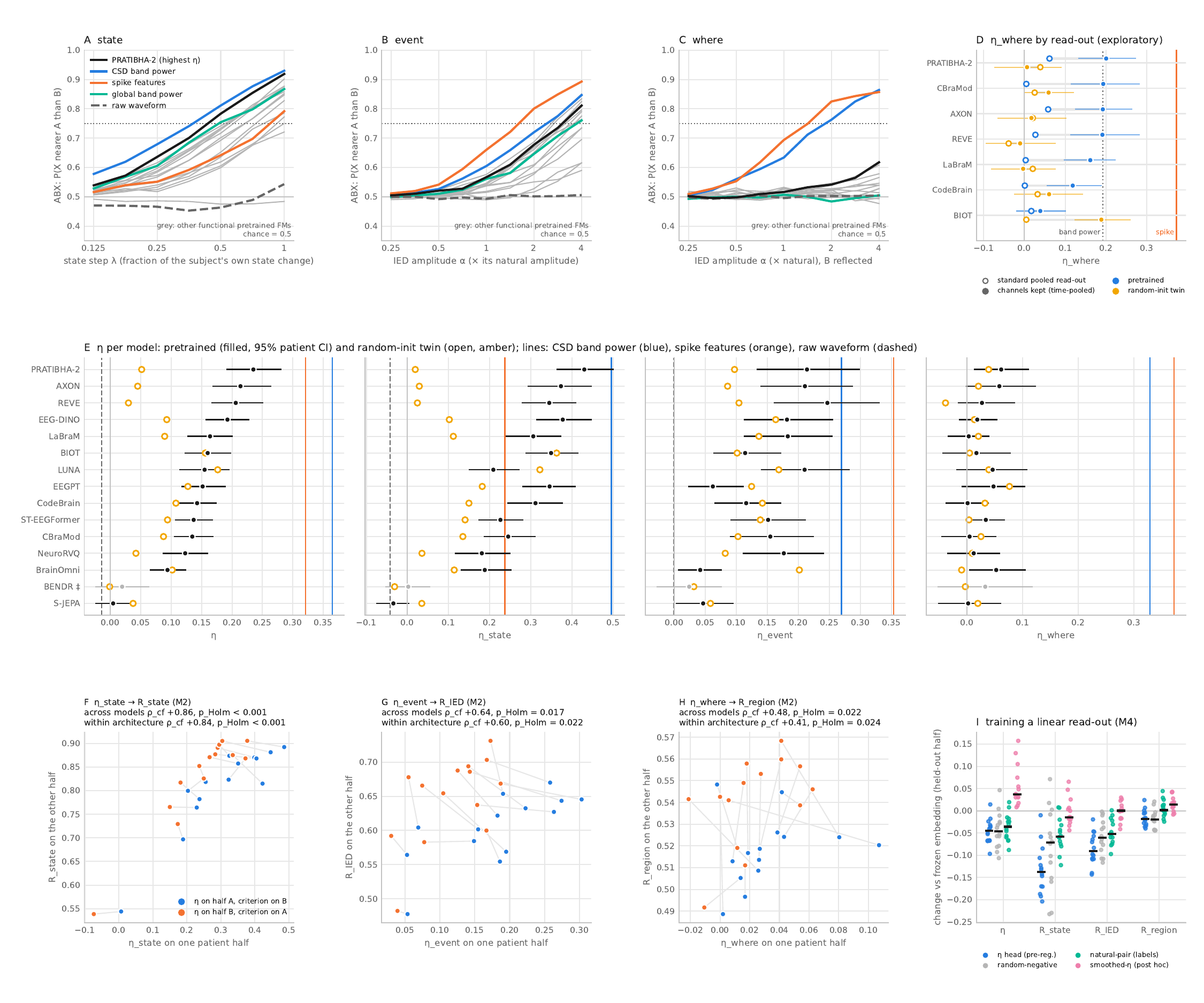}
\caption{\textbf{$\eta$ on 15 pretrained EEG foundation models (Study~1).}
\textbf{A--C}: psychometric functions $\hat P_k(\delta)$ for the state, event and where families; pretrained models in colour, references in grey.
\textbf{D}: $\eta_{\text{where}}$ with the standard mean-pooled read-out against a channel-preserving read-out (exploratory).
\textbf{E}: $\eta$ and its families per model, with random-initialisation twins.
\textbf{F--H}: cross-fitted prediction of natural real-EEG criteria in held-out patients (M2).
\textbf{I}: linear heads trained on one half and evaluated on the other (M4).}\label{fig:main}
\end{figure}

Table~\ref{tab:models} and Figure~\ref{fig:main}A--C,E give $\eta$ for every model. BENDR failed the functional gate (state AUROC 0.54); the other 14 passed. $\eta$ ranged from 0.005 (S-JEPA) to 0.235 [0.192, 0.280] (PRATIBHA-2), followed by AXON (0.214), REVE (0.206) and EEG-DINO (0.193). Every model scored below per-channel band power (0.294), spike features (0.321), expert features (0.350) and CSD (0.365).

Pretraining raised $\eta$ in 11 of 14 functional models, 8 of them with intervals excluding 0 and none with intervals below 0 (sign test $p=0.029$; M1). Nearly all of the gain was in background state: up to +0.41 (PRATIBHA-2), +0.34 (AXON) and +0.32 (REVE), against at most +0.14 for events and +0.07 for location. The two extra twin seeds (R1) put the seed SD of a twin's $\eta$ at 0.011 (median; largest 0.023, LUNA), well below these gains, and with the three-twin mean as baseline M1 held in 12 of 14 models ($p=0.006$). BIOT, BrainOmni, LUNA and S-JEPA gained nothing. Against the three-twin mean, BrainOmni's change becomes slightly positive (+0.017), BIOT's stays at zero (+0.001), and LUNA and S-JEPA remain below their twins.

\paragraph{State.} The best models detect a change of 43--57\% of a subject's own state change three times in four ($\lambda_{75}=0.43$--0.57). Band power needs 40\% and CSD 37\%. For the top three models this was learned: their twins score $\eta_{\text{state}}$ 0.02--0.03. Two untrained architectures, BIOT's and LUNA's, already reach 0.32--0.36.

\paragraph{Events.} The best models score at band-power level (REVE 0.25; PRATIBHA-2, AXON and LUNA 0.21; band power 0.22), well below spike features (0.35). The discharge is in the representation but does not organise it. A linear probe detects an inserted IED at about its natural amplitude in 11 of 14 models, yet the geometry ranks it above an independent re-draw three times in four only at 2.6--3.6 times natural amplitude (8 models), or never (6 models). Expert features need 1.6--1.8 times.

\paragraph{Location.} Every standard embedding is about as blind to where a discharge is as channel-averaged band power: $\eta_{\text{where}}\le0.061$, and $\alpha_{75}$ is never reached, even at 4 times natural amplitude. Spatial references score 0.33--0.37, and even a random convolutional network scores 0.10.

\begin{table}[t]\centering\small
\caption{\textbf{$\eta$ for 15 pretrained EEG foundation models and 8 references (Study~1, pooled halves).} 95\% CIs from the two-way cluster bootstrap. $\lambda_{75}$: the state change, as a fraction of the subject's own, detected three times in four. $\alpha_{75}$: the IED amplitude, as a multiple of natural, at which the event family reaches $P=0.75$ (--: never). $\Delta\eta$: pretrained minus random-initialisation twin. $^\ddagger$BENDR fails the functional gate.}\label{tab:models}
\resizebox{\textwidth}{!}{\begin{tabular}{@{}lccccccc@{}}\toprule
Model & $\eta$ [95\% CI] & state & event & where & $\lambda_{75}$ & $\alpha_{75}$ & $\Delta\eta$ [95\% CI]\\\midrule
PRATIBHA-2 & \textbf{0.235} [0.192, 0.280] & 0.430 & 0.214 & 0.061 & 0.43 & 3.0 & +0.183 [+0.132, +0.234]\\
AXON & 0.214 [0.169, 0.263] & 0.373 & 0.211 & 0.058 & 0.54 & 3.0 & +0.169 [+0.115, +0.227]\\
REVE & 0.206 [0.167, 0.250] & 0.345 & 0.247 & 0.027 & 0.57 & 2.6 & +0.176 [+0.127, +0.227]\\
EEG-DINO & 0.193 [0.158, 0.227] & 0.377 & 0.182 & 0.018 & 0.52 & 3.4 & +0.100 [+0.053, +0.143]\\
LaBraM & 0.164 [0.128, 0.201] & 0.306 & 0.183 & 0.003 & 0.65 & 3.2 & +0.074 [+0.028, +0.117]\\
BIOT & 0.160 [0.123, 0.198] & 0.349 & 0.114 & 0.017 & 0.55 & -- & +0.004 [$-$0.042, +0.053]\\
LUNA & 0.155 [0.115, 0.195] & 0.209 & 0.210 & 0.046 & 1.00 & 2.7 & $-$0.022 [$-$0.061, +0.018]\\
EEGPT & 0.152 [0.118, 0.189] & 0.345 & 0.062 & 0.048 & 0.54 & -- & +0.024 [$-$0.019, +0.066]\\
CodeBrain & 0.143 [0.114, 0.174] & 0.311 & 0.116 & 0.001 & 0.65 & -- & +0.035 [$-$0.006, +0.074]\\
ST-EEGFormer & 0.137 [0.107, 0.167] & 0.226 & 0.151 & 0.034 & 0.80 & 3.6 & +0.043 [+0.008, +0.079]\\
CBraMod & 0.135 [0.105, 0.168] & 0.245 & 0.155 & 0.005 & 0.73 & -- & +0.047 [+0.013, +0.084]\\
NeuroRVQ & 0.123 [0.087, 0.159] & 0.181 & 0.177 & 0.012 & -- & 3.6 & +0.081 [+0.039, +0.124]\\
BrainOmni & 0.094 [0.066, 0.124] & 0.188 & 0.042 & 0.052 & 0.92 & -- & $-$0.008 [$-$0.051, +0.041]\\
S-JEPA & 0.005 [$-$0.023, 0.034] & $-$0.034 & 0.047 & 0.002 & -- & -- & $-$0.033 [$-$0.077, +0.009]\\
BENDR$^\ddagger$ & 0.020 [$-$0.023, 0.063] & 0.002 & 0.024 & 0.033 & -- & -- & --\\\midrule
CSD band power & \textbf{0.365} [0.307, 0.424] & 0.496 & 0.270 & 0.329 & 0.37 & 2.4 & \\
expert features & 0.350 [0.284, 0.420] & 0.380 & 0.331 & 0.340 & 0.54 & 1.8 & \\
spike features & 0.321 [0.255, 0.389] & 0.237 & 0.354 & 0.372 & 0.86 & 1.6 & \\
band power (19 ch) & 0.294 [0.244, 0.342] & 0.467 & 0.223 & 0.192 & 0.40 & 2.7 & \\
band power (channel mean) & 0.182 [0.146, 0.217] & 0.373 & 0.177 & $-$0.005 & 0.49 & 3.7 & \\
random conv.\ net & 0.099 [0.061, 0.142] & 0.083 & 0.117 & 0.096 & -- & -- & \\
raw waveform & $-$0.014 [$-$0.048, 0.017] & $-$0.042 & $-$0.001 & 0.000 & -- & -- & \\
constant & 0 & 0 & 0 & 0 & -- & -- & \\\bottomrule
\end{tabular}}
\end{table}

\subsection{Location is learned, then averaged away (exploratory)}\label{sec:readout}
The standard embedding averages over all output tokens. Most models index tokens by channel and time patch, so the mean pools over channels and cannot see location by construction. For the seven models with a channel-token grid we averaged over time only, keeping one vector per channel (Figure~\ref{fig:main}D). $\eta_{\text{where}}$ rose from about 0 to 0.12--0.20 in six of them (PRATIBHA-2 0.200, CBraMod 0.193, AXON 0.192, REVE 0.191, LaBraM 0.161, CodeBrain 0.118), band-power level with intervals excluding 0, while their twins stayed at $-0.01$ to 0.06. Pretraining had learned location, and the read-out discarded it. BIOT is the exception. Its untrained architecture keeps location (0.19), and its pretraining, which targets robustness to channel sets, removes it (0.04).

Scoring all three families with the channel read-out (robustness analysis R2, exploratory in the Study~2 registration) changed state and event little (within $\pm0.05$, except CodeBrain's state, +0.08), so overall $\eta$ rose mainly through location: PRATIBHA-2 0.274, AXON 0.243, REVE 0.236, LaBraM 0.235, CodeBrain 0.222, CBraMod 0.212, BIOT 0.163. The natural region criterion barely moved ($R_{\text{region}}$ 0.50--0.55 under either read-out). Keeping channels lets a model tell a reflected discharge from the original, but real discharges from different regions remain only weakly separated. Among these seven models, $\eta$ still predicted the natural criteria under the channel read-out ($\rho_{cf}=0.88$/0.91 for state, 0.66/0.84 for event and 0.66/0.64 for where, across models/within architecture; $p=0.002$--0.048 uncorrected, $n=7$). Mixing read-outs across all 14 models kept the state and event results ($\rho_{cf}=0.87$ and 0.72) but lost the location result (0.24, $p=0.12$). Comparisons of location need one read-out for everyone.

\subsection{\texorpdfstring{$\eta$}{eta} as an objective (M4)}\label{sec:m4}
$\eta$ is meant to measure pretrained models, not to train them, but M4 asked whether its triplets could also teach a frozen embedding. The pre-registered prediction failed. A linear head ($D\to64$) trained on one half's triplets with the pre-registered loss, $\operatorname{softplus}(m+d(X,A)-d(X,B))$, \emph{lowered} the other half's $R_{\text{state}}$ and $R_{\text{IED}}$ in 14 of 14 models (median $-0.137$ and $-0.090$). The fault lies in the loss, not in $\eta$. The loss never sees $B_0$. At the bottom of the ladder $B_\delta\approx B_0$, so the loss can fall only by pushing particular windows apart, which amounts to memorising them. On LaBraM even the training half's $\eta$ fell, from 0.20 to 0.08.

A post-hoc head (deviation D1) maximised a smoothed version of the estimator (\ref{eq:cv}) itself, the contrast of $B_\delta$ with $B_0$. It raised held-out $\eta$ in 14 of 14 models, so $\eta$-geometry learned on one set of patients and templates transfers to another. It left held-out real geometry intact (median $\Delta R_{\text{state}}=-0.014$, $\Delta R_{\text{IED}}=0.000$) and beat a head trained on real labels in 14 of 14 models for $R_{\text{state}}$ and 13 of 14 for $R_{\text{IED}}$. It did not add geometry beyond the frozen embedding. A linear head on a frozen encoder cannot create what pretraining did not learn; whether $\eta$ works as a pretraining objective is a separate experiment.

\subsection{Published benchmarks (M5, descriptive)}\label{sec:m5}
EEG-FM-Bench \citep{xiong2026eegfmbench} and AdaBrain-Bench share 4--5 models with our roster. $\eta$'s rank correlations with their published scores ranged from $-0.30$ to $+0.70$, none significant at $n=4$--5, and the two benchmarks ranked their shared models almost in reverse ($\rho=-0.80$). No claim rests on these numbers.

\section{Discussion}\label{sec:discussion}

\paragraph{What pretraining learns.}
Across 15 open models, self-supervised pretraining teaches the background state. The best models come close to band power at detecting a change in a subject's own state, and their gain over untrained twins is large and almost all on this axis. Pretraining also learns where discharges are, but the standard read-out averages that away. It does not organise the representation around discharges: an IED that a linear probe detects at its natural amplitude moves the geometry reliably only at about three times that amplitude, or never. No model beat per-channel band power overall. At current scale, pretraining on scalp EEG has learned rhythm before it has learned events.

\paragraph{Why the measurement can be trusted.}
By construction, any map blind to a change, collapse included, scores exactly zero in every sample (Proposition~\ref{prop:zero}; V1). The control variate makes the estimate exact at chance and cuts its variance where changes are small (Proposition~\ref{prop:unbiased}). The raw signal, which registers every change, still scores near zero, because the design balances the energy a change adds or removes (Section~\ref{sec:families}; V2). $\eta$ is reliable across disjoint patients (V7). The decisive evidence is that it predicts how embeddings organise real, unmanipulated EEG in patients it never saw, across models and within architecture (M2). The within-architecture result carries the most weight. Only pretraining differs there, so a confound shared by architectures cannot explain it: the change pretraining makes to $\eta$ predicts the change it makes to real-EEG geometry. Study~2 carried both results to a new centre, new subjects and clinical seizure recordings, with predictors fixed before those data were touched.

\paragraph{Why measure the pretrained model.}
$\eta$ can be computed for any frozen encoder, including a fine-tuned one, and its triplets can serve as an objective (Section~\ref{sec:m4}). It was built for the pretrained model because that is where the field is blind. After fine-tuning, the task labels say what the model was taught. Before it, nothing does.

\paragraph{Organisation versus information.}
Distances matter whenever a frozen embedding is used without a trained head: retrieval, clustering, nearest-neighbour labelling, search across patients. Linear probes recover state and IED presence from almost every model, yet the geometry is often not organised by them. A model can contain a discharge without placing it.

\paragraph{Targets for the next generation.}
\begin{enumerate}\setlength\itemsep{1pt}
\item \emph{Discharges are the open problem, not state.} The deficit is in organisation rather than information, which points at the pretraining objective rather than at capacity.
\item \emph{Do not average channel tokens.} Mean-pooling discards location the backbone has learned. A read-out that keeps spatial structure restores it, and $\eta_{\text{where}}$ checks it.
\item \emph{Get channel flexibility from the input layer, not from invariance in the embedding.} Training for channel-set invariance removed location from BIOT.
\item \emph{If $\eta$ is used as a loss, contrast $B_\delta$ with $B_0$.} The plain triplet loss rewards memorisation.
\end{enumerate}

\paragraph{Limitations.}
Each family covers one kind of meaning. The state morph moves the spectrum but adds no sleep graphoelements, events are IEDs only, and location is a coarse reflection. Study~1 has 12--16 patients per half and family, and model-level tests have $n=14$. $\eta$ is within-subject by design: it does not measure how different people's EEG are aligned, and it did not predict cross-subject nearest-neighbour classification (E3, E7), so applications that compare windows across people need a further check. Some models were pretrained on the TUH EEG corpus, which may include the TUSZ recordings of Addendum~A, and their unsupervised exposure cannot be ruled out model by model. On TUSZ, $\eta_{\text{state}}$ predicted seizure geometry better than $\eta_{\text{event}}$; the TUH event corpus (TUEV), which would test the event and where families directly, was not available with its annotations. The region criterion has a low ceiling for every reader, so the location tests rest on small differences. The primary read-out is each model's standard mean-pooled embedding, and Section~\ref{sec:readout} shows that the read-out matters. The objective result rests on a post-hoc head and says nothing about pretraining with $\eta$. The benchmark comparison has very few shared models.

\section{Conclusion}
Pretraining is supposed to teach an EEG model what EEG is. $\eta$ measures whether it did, on the frozen pretrained encoder, in physiological units, with exact chance behaviour and the right invariances. It is reliable, and it predicts how embeddings organise real EEG in unseen patients, at an independent centre, in new subjects and in clinical seizure recordings. Applied to 15 open foundation models, it finds that pretraining has learned the background state, has not organised discharges, and has hidden location behind the read-out. Each of these is a target the next generation of models can be checked against.

\section*{Data and code availability}\label{sec:availability}
Code is available at \url{https://github.com/jeetblahiri/eeg-ness-eta}. The ABX banks and embeddings can be regenerated from the public data with the released scripts. The frozen specifications, registration documents and their hashes are available from the corresponding author. All data are public: vepiset (Figshare, doi:10.6084/m9.figshare.28069568), EEGMMIDB (PhysioNet), LEMON (MPI Leipzig) and TUSZ v2.0.3 from the Temple University Hospital EEG corpus, available under licence from the Neural Engineering Data Consortium. TUSZ-derived windows are not redistributed. Model checkpoints are those in Table~\ref{tab:roster}.

\section*{Ethics statement}
This study used only publicly available, de-identified EEG datasets, each released by its originating institution under its own ethical approval. No new data were collected.

\section*{Funding}
This research received no external funding.

\section*{Competing interests}
PRATIBHA-2 and AXON were developed at Mannas, the second author's affiliation; they were scored from their public checkpoints with the same frozen pipeline as every other model. The authors declare no other competing interests.

\bibliographystyle{unsrtnat}
\bibliography{refs}

\appendix
\section{Proofs}\label{app:proofs}

\paragraph{Setting.}
Fix $k$, $\delta$ and $f$, and write $z_W=f(W)$. For embeddings $x,a,b$ let $D(x;a,b)=d(x,b)-d(x,a)$ and
\[
\abx_\tau(x;a,b)=\begin{cases}1, & D(x;a,b)>\tau,\\ 0, & D(x;a,b)<-\tau,\\ \tfrac12, & |D(x;a,b)|\le\tau,\end{cases}
\]
which is (1) when $\tau=0$. Anchor $i$ has three windows $W_{i1},W_{i2},W_{i3}$. The role draw $J_i$ is uniform on $\{1,2,3\}$ and independent of the windows, of the inserted discharges and of the other anchors' draws. Then $B_{i,0}=W_{iJ_i}$, and the other two windows, $W_{ip}$ and $W_{iq}$, are scored as $(X,A)$ in both orders:
\[
S_i(\delta)=\tfrac12\Big[\abx_\tau\big(z_{W_{ip}};z_{W_{iq}},z_{B_{i,\delta}}\big)+\abx_\tau\big(z_{W_{iq}};z_{W_{ip}},z_{B_{i,\delta}}\big)\Big],\qquad N_i=S_i(0).
\]
In the event family, $S_i$ and $N_i$ also average the second direction, which has the same structure. In the implementation, $\tau$ is $10^{-5}$ times the median distance between a bank's $X$ and $A$ windows, so it depends slightly on the role draws. The statements below then hold up to comparisons that fall inside the band, which happened in at most 9 of 31,836 comparisons for any non-constant encoder (Section~\ref{sec:validity}).

\begin{lemma}[Antisymmetry]\label{lem:anti}
For any embeddings, $\abx_\tau(x;b,a)=1-\abx_\tau(x;a,b)$. For any three embeddings $z_1,z_2,z_3$, the average of $\abx_\tau(z_{\pi(1)};z_{\pi(2)},z_{\pi(3)})$ over the six permutations $\pi$ of $\{1,2,3\}$ is $\tfrac12$.
\end{lemma}
\begin{proof}
Swapping $a$ and $b$ negates $D$. This exchanges the cases $D>\tau$ and $D<-\tau$ and leaves the case $|D|\le\tau$ alone, so an outcome of 1 becomes 0, 0 becomes 1, and $\tfrac12$ stays $\tfrac12$. The six permutations form three pairs that share $\pi(1)$ and swap $\pi(2)$ with $\pi(3)$. Each pair sums to 1, so the six outcomes sum to 3.
\end{proof}

\paragraph{Proof of Proposition~\ref{prop:zero}.}
(i) Each of the anchor's ABX outcomes depends on the embeddings only through $d(z_X,z_A)$ and $d(z_X,z_B)$. If $z_{B_{i,\delta}}=z_{B_{i,0}}$, the outcome with $B_{i,\delta}$ and the outcome with $B_{i,0}$ compare the same two numbers. Hence $S_i(\delta)=N_i$, and every summand of (\ref{eq:cv}) vanishes. Then $\hat P_k(\delta_j)=\tfrac12$ at every level, and $\hat\eta_k=\frac1L\sum_j(2\cdot\tfrac12-1)=0$. The argument uses nothing about the windows, the tie band or the other anchors, so it holds in every sample. A constant encoder gives every window the same embedding and satisfies the condition for every family.

(ii) $S_i(\delta)$ is the same function of the anchor's embeddings, with $z_{B_{i,\delta}}$ in place of $z_{B_{i,0}}$, as $N_i$ is of the unchanged ones. If the two collections have the same joint law, then $\E S_i(\delta)=\E N_i=\tfrac12$, the last step by Proposition~\ref{prop:unbiased}(i). So $P_k(\delta)=\tfrac12$ at every level, and $\E\hat\eta_k=\frac1L\sum_j\big(2\,\E\hat P_k(\delta_j)-1\big)=0$, because $\E\hat P_k=P_k$. If each window's features are drawn independently of its content, the embeddings are i.i.d.\ whatever the windows, and the condition holds. \qed

\begin{lemma}[Channel-pooled power under reflection]\label{lem:pool}
Let $q(w)=\sum_c w_c^{\top}Kw_c$, where $w_c\in\mathbb{R}^T$ is channel $c$ of a window and $K$ is a symmetric $T\times T$ matrix, and let $\rho$ be a permutation of the channels. For a background $b$ and a discharge $e$,
\[
q(b+\rho e)-q(b+e)=2\sum_c b_c^{\top}K\big(e_{\rho(c)}-e_c\big),
\]
which has zero mean whenever $\E[b\mid e]=0$.
\end{lemma}
\begin{proof}
Expanding, $q(b+\rho e)=q(b)+2\sum_c b_c^{\top}Ke_{\rho(c)}+\sum_c e_{\rho(c)}^{\top}Ke_{\rho(c)}$. Because $\rho$ is a bijection, the last sum equals $\sum_c e_c^{\top}Ke_c$. Subtracting the same expansion with $\rho$ the identity gives the result.
\end{proof}
Channel-averaged band power is $\log q$, with $K$ the band-limited periodogram matrix divided by the number of channels, applied after a common average reference, which commutes with $\rho$. In the where family, $B_\delta=b+\alpha\rho e$ and $B_0=b+\alpha e$, where the discharge's scale depends on the background only through its RMS. A zero-mean background whose sign is independent of its RMS has $\E[b\mid e]=0$. The feature then moves only through a zero-mean cross term, and its $\eta_{\text{where}}$ is near zero but not exactly zero.

\paragraph{Proof of Proposition~\ref{prop:unbiased}.}
(i) Condition on the anchor's three windows and, for events, on the inserted discharges, so that only $J_i$ remains random. Writing $\{p,q\}=\{1,2,3\}\setminus\{J\}$,
\[
\E[N_i\mid\text{windows}]=\frac13\sum_{J=1}^{3}\frac12\Big[\abx_\tau(z_{W_p};z_{W_q},z_{W_J})+\abx_\tau(z_{W_q};z_{W_p},z_{W_J})\Big].
\]
This is the average over all six permutations of the three embeddings, which is $\tfrac12$ by Lemma~\ref{lem:anti}. The second direction of the event family has three windows that each carry the discharge, and the same argument applies to it. Since the identity holds for every realisation of the windows,
\[
\E[\hat P_k(\delta)\mid\text{windows}]=\tfrac12+\frac1n\sum_i\Big(\E[S_i(\delta)\mid\text{windows}]-\tfrac12\Big)=\frac1n\sum_i\E[S_i(\delta)\mid\text{windows}],
\]
the conditional mean of the plain estimator. Averaging over the windows gives $\E\hat P_k(\delta)=\frac1n\sum_i\E S_i(\delta)=P_k(\delta)$. The random role draw is also why temporal proximity cannot favour any role: which of the three windows plays $B$ is independent of when it was recorded.

(ii) Fix one of the anchor's triplets, and let $D_0=D(z_X;z_A,z_{B_{i,0}})$ and $D_\delta=D(z_X;z_A,z_{B_{i,\delta}})$. By the triangle inequality,
\[
|D_\delta-D_0|=\big|d(z_X,z_{B_{i,\delta}})-d(z_X,z_{B_{i,0}})\big|\le\|z_{B_{i,\delta}}-z_{B_{i,0}}\|=\varepsilon_i .
\]
If $|D_0|>\varepsilon_i+\tau$, then $D_\delta$ has the sign of $D_0$ and $|D_\delta|>\tau$, so the two outcomes agree. Hence $S_i(\delta)\ne N_i$ only if some triplet of the anchor has $|D_0|\le\varepsilon_i+\tau$, that is, only if $m_i\le\varepsilon_i+\tau$. (In the event family $\varepsilon_i$ is the same in both directions, since each pairs the window with and without the discharge.) Let $U_i=S_i(\delta)-N_i$, so that $|U_i|\le1$ and $\hat P_k(\delta)-\tfrac12=\bar U$. Since the square of a mean is at most the mean of the squares,
\[
\operatorname{Var}\hat P_k(\delta)\le\E\bar U^{2}\le\frac1n\sum_i\E U_i^{2}\le\frac1n\sum_i\Pr(U_i\ne0)\le\frac1n\sum_i\Pr(m_i\le\varepsilon_i+\tau),
\]
which is (\ref{eq:varbound}). It needs no independence between anchors, which share patients and templates. If the anchors are independent, $\operatorname{Var}\bar U=n^{-2}\sum_i\operatorname{Var}U_i$, and the same steps give the extra factor $1/n$. If $f$ is continuous and $B_{i,\delta}\to B_{i,0}$, then $\varepsilon_i\to0$. On the event $\{m_i>\tau\}$ the indicator of $\{m_i\le\varepsilon_i+\tau\}$ is eventually 0, so by Fatou's lemma $\limsup_{\delta\to0}\Pr(m_i\le\varepsilon_i+\tau)\le\Pr(m_i\le\tau)$, the probability of a tie. The plain estimator's summands $S_i(\delta)$ instead converge to $N_i$, a chance-level outcome whose variance does not shrink. \qed

\paragraph{Proof of Proposition~\ref{prop:inv}.}
(i) For any $u$ and $v$, $\|g(u)-g(v)\|=c\|Q(u-v)\|=c\|u-v\|$, because $Q^{\top}Q=I$. Every distance between embeddings is therefore multiplied by $c$, including the $X$--$A$ distances that set $\tau$, so $\tau$ is multiplied by $c$ as well. Each outcome compares $D$ with $\pm\tau$, and multiplying both by $c>0$ changes no comparison. The outcomes are identical, and so is everything computed from them: $S_i$ and $N_i$, $\hat P_k$ at every level, $\eta_k$, $\eta$, the isotonic fit and $\delta_{75}$. The bootstrap reweights anchors with weights that depend only on patient identities, so every replicate, and hence every interval, is unchanged.

(ii) Every reported quantity is a function of the outcomes, and each outcome is fixed by the comparison of $d(z_X,z_B)$ with $d(z_X,z_A)\pm\tau$.

For the negative statement, take two coordinates, with the meaning moving the first by a small amount and realisation noise dominating the second. Multiplying the first coordinate by $\gamma$ lets the meaning dominate distances as $\gamma\to\infty$ and removes it from them as $\gamma\to0$, so $\eta$ changes with $\gamma$. \qed

\paragraph{Proof of Proposition~\ref{prop:noise}.}
Let $\xi_X,\xi_A,\xi_B$ be the noise vectors, $u=\xi_X-\xi_A$ and $v=\xi_X-\xi_B$. Then
\[
T=\|\alpha+u\|^2-\|\beta+v\|^2=-\Delta+2L+H, \qquad L=\alpha\cdot u-\beta\cdot v, \qquad H=\|u\|^2-\|v\|^2.
\]
\emph{Mean.} $\E\|u\|^2=\E\|v\|^2=2D\sigma^2$, so $\E H=0$, and $L$ is a linear form in zero-mean Gaussians, so $\E L=0$.

\emph{Variance of $L$.} $\operatorname{Var}(\alpha\cdot u)=\alpha^{\top}\operatorname{Cov}(u)\,\alpha=2\sigma^2\|\alpha\|^2$, likewise $\operatorname{Var}(\beta\cdot v)=2\sigma^2\|\beta\|^2$, and $\operatorname{Cov}(\alpha\cdot u,\beta\cdot v)=\alpha^{\top}\operatorname{Cov}(u,v)\,\beta=\sigma^2\,\alpha\cdot\beta$, because $\operatorname{Cov}(u,v)=\operatorname{Var}(\xi_X)=\sigma^2I$. Hence $\operatorname{Var}(2L)=4\big(2\sigma^2\|\alpha\|^2+2\sigma^2\|\beta\|^2-2\sigma^2\alpha\cdot\beta\big)=8\sigma^2(\|\alpha\|^2+\|\beta\|^2-\alpha\cdot\beta)$.

\emph{Variance of $H$.} Write $H=(u-v)\cdot(u+v)$, with $u-v=\xi_B-\xi_A\sim\mathcal N(0,2\sigma^2I)$ and $u+v=2\xi_X-\xi_A-\xi_B\sim\mathcal N(0,6\sigma^2I)$. Their cross-covariance is $\operatorname{Var}(\xi_A)-\operatorname{Var}(\xi_B)=0$, and being jointly Gaussian they are independent. $H$ is therefore a sum of $D$ independent products of an $\mathcal N(0,2\sigma^2)$ and an $\mathcal N(0,6\sigma^2)$ variable, each with variance $12\sigma^4$, and $\operatorname{Var}H=12D\sigma^4$.

\emph{Cross term.} $\operatorname{Cov}(L,H)=\E[LH]$ is a sum of third moments of zero-mean Gaussians, hence 0. This gives (\ref{eq:noise}).

\emph{Part (i).} Divide by $\sigma^2$. The term $-\Delta/\sigma^2$ tends to 0, and $2L/\sigma^2$ has variance of order $\sigma^{-2}$, so it tends to 0 in probability. $H/\sigma^2$ has a fixed law, that of $\sum_d g_dh_d$ with independent $g_d\sim\mathcal N(0,2)$ and $h_d\sim\mathcal N(0,6)$, which is continuous and symmetric about 0. By Slutsky's theorem $T/\sigma^2$ converges in law to it, so $\Pr(T<0)\to\tfrac12$. The tie band does not change this: in the limit, $(\tilde d(X,B)-\tilde d(X,A))/\sigma$ is a function of the scaled noise alone and changes sign when $\xi_A$ and $\xi_B$ are exchanged, so its law is symmetric and the outcome's mean tends to $\tfrac12$. By dominated convergence over triplets, $P_k(\delta)\to\tfrac12$. Noise added independently to $B_\delta$ and $B_0$ is not cancelled by the control variate, but $\E\hat P_k=P_k$ still holds, so $\E\hat\eta_k\to0$.

\emph{Part (ii).} With $\sigma^2=\mathrm{sd}^2s^2/D$, (\ref{eq:noise}) gives $\operatorname{Var}T=8c\,\mathrm{sd}^2s^4/D+12\,\mathrm{sd}^4s^4/D=(\mathrm{sd}^2s^4/D)(8c+12\,\mathrm{sd}^2)$. Taking the square root and dividing by $|\E T|=\kappa s^2$ gives the ratio. $H$ is a sum of $D$ independent terms, so for large $D$ the central limit theorem makes $T$ approximately normal, and $\Pr(T<0)\approx\Phi(\Delta/\operatorname{SD}[T])$ when $\Delta>0$. When $12\,\mathrm{sd}^2\ll8c$, the ratio grows as $\mathrm{sd}/\sqrt D$; when $12\,\mathrm{sd}^2\gg8c$, it grows as $\mathrm{sd}^2/\sqrt D$, and holding it fixed needs $\mathrm{sd}\propto D^{1/4}$. \qed

\paragraph{The raw signal (Section~\ref{sec:families}).}
Treat windows as vectors, with backgrounds that are independent across windows, have zero mean, and have a sign independent of their RMS. If the change adds $\Delta$ to $B$, so that $B_\delta=B_0+\Delta$, then
\[
\E\,d^2(X,B_\delta)-\E\,d^2(X,B_0)=\E\|\Delta\|^2-2\,\E\big[(X-B_0)\cdot\Delta\big].
\]
In the first direction of the event family, $X=b_1$, $B_0=b_3$ and $\Delta=\alpha e_3$, the discharge as inserted in $B$, so the change is $\alpha^2\E\|e_3\|^2$. In the second, $X=b_1+\alpha e_1$, $B_0=b_3+\alpha e_3$ and $\Delta=-\alpha e_3$, and the change is $-\alpha^2\E\|e_3\|^2+2\alpha^2\E[e_1\cdot e_3]$. The two directions cancel except for $\E[e_1\cdot e_3]$, the overlap of two independently timed discharges. Each lasts 1.2~s, and their peaks fall anywhere in a 6-s span. In the where family, $\Delta=\alpha(\rho e_3-e_3)$, and because $\|\rho e_3\|=\|e_3\|$ the change reduces to the overlap term $-2\alpha^2\E[e_1\cdot(\rho e_3-e_3)]$. In the state family, $X$ is independent of $B$'s sample path, so the change is the change in $B$'s energy. For a window of state A morphed toward state B, this is $\sum S_A(e^{\lambda R}-1)\approx\lambda\sum S_AR$, summing over channels and frequencies, with $S_A$ the state-A spectrum and $R=\log(S_B/S_A)$. For a window of state B morphed back, it is about $-\lambda\sum S_BR$. Each term is of first order in the state difference, and they have opposite signs. Their sum, $-\lambda\sum(S_B-S_A)\log(S_B/S_A)\le0$, is of second order, and its sign matches the raw waveform's slightly negative $\eta_{\text{state}}$ ($-0.04$).

\section{Supplementary figure}\label{app:supp}
\setcounter{figure}{0}\renewcommand{\thefigure}{S\arabic{figure}}
\begin{figure}[h]\centering
\includegraphics[width=\textwidth]{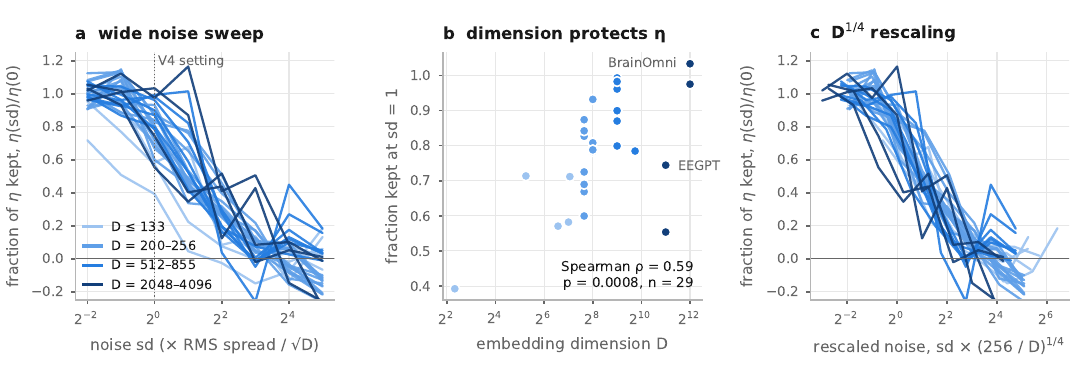}
\caption{\textbf{$\eta$ under embedding noise} (exploratory sweep, 29 encoders with $\eta>0.05$).
\textbf{a}~Fraction of $\eta$ kept as isotropic Gaussian noise grows, in V4's unit (sd $\times$ RMS spread $/\sqrt D$). Every curve falls to about zero; small noise can move $\eta$ slightly either way.
\textbf{b}~At V4's setting (sd~1), the fraction kept rises with the embedding dimension $D$, as Proposition~\ref{prop:noise} predicts.
\textbf{c}~The same curves against sd $\times(256/D)^{1/4}$, the rescaling implied by the large-noise limit. The dependence on $D$ largely disappears ($\rho=0.23$ at sd~1), although the spread across encoders does not shrink: encoders differ in more than $D$.}\label{fig:noise}
\end{figure}

\section{Deviations from the pre-registrations}\label{app:deviations}
\begin{description}\setlength\itemsep{0pt}
\item[D1] \emph{Post-hoc M4 arm.} A smoothed-$\eta$ head was added after the pre-registered head failed. Its settings were chosen from an 8-setting grid on one model, and the full grid is reported.
\item[D2] \emph{Subject set pinned.} The EEGMMIDB subject list was pinned to the Study~1 cache after the Study~2 download had enlarged the local cache. This code fix leaves every Study~1 number unchanged, which we verified for all 38 encoders.
\item[S2-D1] \emph{LEMON source.} The LEMON files were taken from the provider's S3 copy, which is byte-identical to the mirror. Halves use the original subject IDs. Both were decided before any embedding.
\item[S2-N1] \emph{Addendum~A details.} Points the addendum left open were fixed in code before scoring: a window that fails the quality check is skipped and the next candidate taken, and the interictal grid starts at 30~s. 48 of 57 eligible patients were included; 8 lacked four interictal windows far enough from a seizure, and 1 had no ictal window that passed the quality check.
\end{description}

\end{document}